\documentclass[sigconf,nonacm]{acmart}

\setcopyright{none}
\usepackage{pgfplots}
\pgfplotsset{compat=1.18}
\usepackage{booktabs}
\usepackage{amsmath}
\usepackage{graphicx}
\usepackage{microtype}
\usepackage{pifont}
\usepackage[dvipsnames]{xcolor}
\usepackage{tabularx}
\renewcommand{\checkmark}{\ding{51}}
\begin{document}
\flushbottom

\title{Atmosphere-Aware Place Discovery: Semantic Urban Mapping with Multimodal Vibe Enrichment}

\author{Mikhail Aizinov}
\email{mikhail.aizinov@tum.de}
\affiliation{%
  \institution{Department of Operations and Technology\\Technical University of Munich}
  \city{Munich}
  \country{Germany}
}
\author{Wanyun Ling}
\email{wanyun.ling@tum.de}
\affiliation{%
  \institution{Department of Operations and Technology\\Technical University of Munich}
  \city{Heilbronn}
  \country{Germany}
}
\author{Evgenii Kniazev}
\email{evgenii.kniazev.etu@univ-lille.fr}
\affiliation{%
  \institution{University of Lille}
  \city{Lille}
  \country{France}
}
\author{Chenxi Liu}
\authornote{Corresponding authors.}
\email{chenxi.liu@cair-cas.org.hk}
\affiliation{%
  \institution{Hong Kong Institute of Science \& Innovation\\Chinese Academy of Sciences}
  \city{Hong Kong}
  \country{China}
}
\author{Ziyue Li}
\authornotemark[1]
\email{ziyue.li@tum.de}
\affiliation{%
  \institution{Department of Operations and Technology, Heilbronn Data Science Center, Munich Data Science Institute\\Technical University of Munich}
  \city{Heilbronn}
  \country{Germany}
}

\begin{abstract}
Current geographic information systems rely on rigid, categorical metadata, failing to capture the atmospheric nuances that drive urban exploration. People navigate cities not by administrative labels, but by the alignment between ephemeral intent---a specific ``vibe'' or mood---and the experiential quality of a place. To bridge this semantic gap, we present VibeMap, an urban mapping system that centers retrieval on human intent. VibeMap fuses user-generated reviews, place photographs, and geographic context into a unified vector framework. It constructs atmosphere-oriented place representations via two-level Leiden community detection, enriches these with visual attributes from a vision-language model, and optimizes neighbourhood-level coherence through contrastive spatial learning. Users explore high-dimensional embeddings via an interactive Discovery Plane with automatically derived semantic axes. Evaluated on a 320-case adversarial benchmark over a 1{,}333-POI London corpus,
VibeMap improves neighbourhood coherence from 0.621 to 0.758 and outperforms all baselines, including BM25 (HR@10: 10.6\% vs. 8.8\%) and state-of-the-art dense retrievers (multilingual-e5-large, BGE-M3). Visual enrichment yields selective gains for visually distinctive categories (Forest: +21pp HR@10), while text-assigned vibe labels remain more robust for text-rich categories (Historical, Active,
Relax).
\end{abstract}

\keywords{Semantic urban mapping, POI retrieval, vibe-aware search, vision-language models, contrastive spatial learning, discovery plane}

\maketitle

\section{Introduction}

\begin{figure}[h]
\centering
\includegraphics[width=\columnwidth]{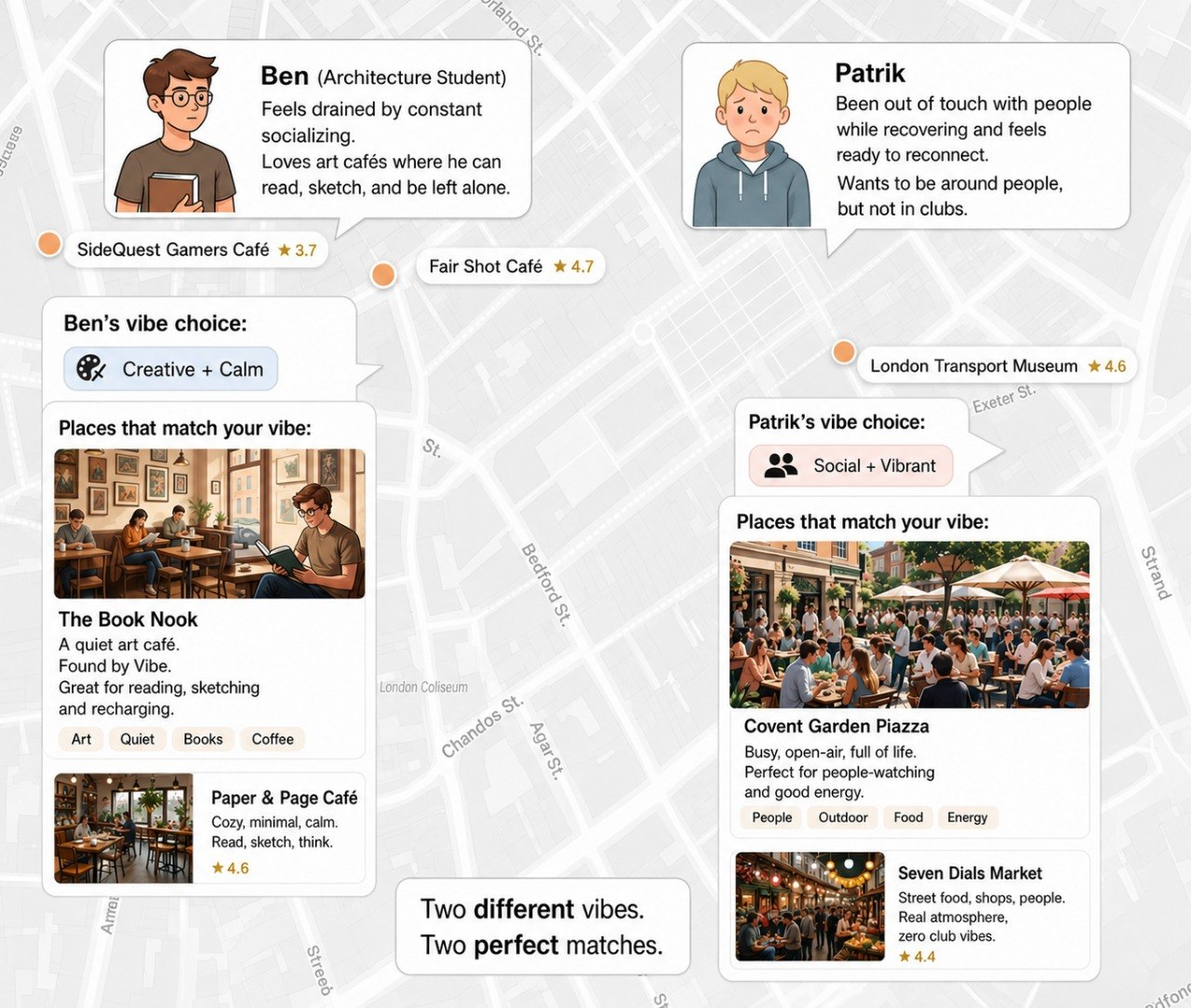}
\caption{Vibe-aware place discovery with VibeMap. Two users select different vibe
profiles and receive personalized recommendations: Ben chooses \textit{Creative\,+\,Calm} 
and is matched with quiet art cafés, while Patrik chooses \textit{Social\,+\,Vibrant} and
is matched with lively public places.}
\label{fig:motivation}
\end{figure}

Geographic information systems (GIS) have long been optimized for structural and
navigational tasks: representing cities through coordinates, routing networks,
administrative boundaries, and categorical Points of Interest (POIs)~\cite{ideofurb2023,zheng2014urban}.
These systems are highly effective for mobility-oriented search, such as locating
nearby restaurants or planning routes, but they remain limited in representing the
experiential and atmospheric qualities of urban space.
A user searching for ``a vibrant street-art district with an underground feel,''
``a quiet riverside café for reflective work,'' or ``an ancient woodland with no
footpaths'' is expressing perceptual intent rather than categorical intent.
Such queries depend on ambience, visual character, social energy, and local
context---signals that conventional map search systems do not encode in structured
geographic metadata.
Figure~\ref{fig:motivation} illustrates this distinction: two users in the same
urban environment express different experiential needs and should therefore
receive different place recommendations, even if their geographic location or
broad POI category preferences overlap.

The distinction illustrated in Figure~\ref{fig:motivation} reflects a broader
understanding of how people perceive and navigate urban environments.
The importance of this gap is well established in urban theory.
Urban theorists including Kevin Lynch~\cite{lynch1960image} and Yi-Fu
Tuan~\cite{tuan1977space} argued that people cognitively represent cities not
only through geometric structure but also through experiential constructs such as atmosphere, identity, and sense of place.
This perspective suggests that meaningful place discovery depends not only on
where locations are, but also on how they are perceived and experienced by
different users.
Recent advances in large language models (LLMs)~\cite{brown2020gpt3} and
vision-language models (VLMs)~\cite{radford2021clip} make this increasingly
computationally feasible at city scale: dense semantic embeddings can represent
nuanced descriptions from user-generated content~\cite{goodchild2007citizens,haklay2008openstreetmap},
while multimodal foundation models can infer perceptual signals directly from
images~\cite{unlthepot2025,larlanmod2025}.
Together, these developments create an opportunity to move geographic retrieval beyond structural indexing toward perception-aware place discovery.

However, existing semantic and LLM-based urban retrieval systems remain limited in three important ways.
First, most approaches remain predominantly text-centric, relying on reviews or structured descriptions alone~\cite{zhang2025poi,tangtourism2025,an2025}.
This is insufficient for many perceptual queries because visually distinct places often attract highly similar language: for example, an ancient woodland and a manicured urban park may both receive reviews such as ``peaceful walk'' or ``great for families,'' while conveying very different atmospheric experiences visually.
Second, many systems represent each POI with a single document, profile, or embedding vector~\cite{reimers2019sentencebert,zhang2025poi,wang2024multilingual,chen2024bge}, thereby collapsing the thematic multiplicity of place: a caf\'e may simultaneously feel
creative, social, and reflective depending on context.
Third, urban datasets~\cite{goodchild2007citizens,haklay2008openstreetmap} contain many low-review or semantically sparse venues \cite{yelp2024dataset,ideofurb2023,enrbuifun2024}
whose experiential meaning cannot be inferred from textual evidence alone. These limitations reduce retrieval quality precisely for the atmosphere-driven and perception-heavy queries where semantic mapping is most needed.

To this end, we present \textbf{VibeMap}, an atmosphere-aware urban mapping
framework for perceptual POI discovery. VibeMap represents each venue through
multiple review-derived semantic facets, assigns interpretable vibe labels,
enriches vibe representations by combining signals extracted from text and
inferred from place photographs --- a process we call \emph{multimodal vibe
enrichment}, and uses contrastive spatial learning to improve
neighbourhood-level coherence for sparse POIs.
This design directly responds to the limitations of existing systems:
multi-facet representations preserve the thematic multiplicity of places rather
than collapsing each POI into a single vector; visual grounding helps distinguish
atmospheres that reviews under-specify, especially for visually distinctive
categories such as street art, natural landscapes, architecture, and interior
spaces; and geographic context provides an important prior for semantically
sparse or neutral venues, which often inherit experiential character from their
surrounding neighbourhoods. For example, a bench on Brick Lane is embedded in a
markedly different urban atmosphere than a bench in a financial district, even
when both contain little descriptive text. The resulting representations support
both ranked retrieval and exploratory browsing through the discovery plane, a
two-dimensional interface for navigating the city's semantic-atmospheric
landscape.

Our main contributions are summarized as follows:
\begin{itemize}
  \item We propose VibeMap, an atmosphere-aware place discovery framework that represents each place through multiple review-derived semantic facets via a two-level Leiden clustering, preserving the thematic multiplicity of urban places.

  \item We introduce a multimodal vibe enrichment strategy that assigns interpretable vibe labels from textual facets, complements them with visual signals from place photos, and incorporates neighbourhood vibe context through neighbourhood-aware contrastive fine-tuning for sparse POIs.

  \item We design a discovery plane, an interactive two-dimensional interface for exploratory atmosphere-based city navigation that clusters semantically related facets and links them to their spatial distribution on the map.

  \item We construct a 320-case adversarial benchmark across twelve POI categories over 1,333-POI London corpus. Experimental results demonstrate that VibeMap improves perceptual POI retrieval over keyword and single-centroid dense retrieval baselines, while supporting exploratory atmosphere-based city navigation through the discovery plane.

\end{itemize}

\section{Related Work}
\label{sec:related_work} 

\subsection{Semantic and Intent-Aware POI Retrieval}

Point-of-interest retrieval has traditionally relied on lexical matching over
place names, categories, addresses, and structured geo-textual
metadata~\cite{chen2021geosurvey}. Such systems are effective for categorical
and navigational queries, but less suitable for perceptual queries in which
users express desired experiences rather than canonical POI types. For example,
a query such as an ``underground creative atmosphere'' may not mention any POI
category, and relevant places may not share explicit keywords with the query.

Dense retrieval partially addresses this limitation by embedding queries and
POIs into shared semantic spaces, building on distributed word representations
and transformer-based language models~\cite{mikolov2013word2vec,devlin2019bert,vaswani2017attention}.
For POI search, recent work shows that dense representations can improve over
keyword baselines by capturing implicit geographic and contextual
intent~\cite{zhang2025poi}. LLM-based spatial inference and embedding-based
representations of geographic metadata further show that semantic models can
improve over tag matching and structural baselines for urban understanding
tasks~\cite{alig2025,enrbuifun2024}.

However, most semantic POI retrieval systems still target topical, functional,
or categorical relevance and often represent each POI as a single document,
profile, or embedding vector. This is insufficient for atmosphere-aware
retrieval, where relevance may depend on several coexisting experiential facets
of the same venue. VibeMap therefore uses two-level Leiden clustering to
preserve multiple atmosphere-oriented facets within each POI and retrieve
against the facet that best matches the user's intent.

Intent-aware urban recommendation moves closer to this goal by modeling user
experience more explicitly. UGuideRAG decomposes tourist attraction search into
dimensions such as landscape, activities, and atmosphere~\cite{tangtourism2025},
while LLM-based cognitive-map recommendation uses structured knowledge and
language reasoning for neighbourhood information retrieval~\cite{an2025}.
These approaches show that users often search for places according to desired
experiences rather than fixed categories. Yet they commonly rely on text-derived or structured descriptions, and they do not fully address visually
grounded atmosphere, sparse POIs, or the thematic multiplicity of individual
venues.
Recent transformer-based POI attribution systems such as
POIFormer~\cite{saxena2025poiformer} further show how rich contextual and
behavioral signals can improve scalable POI modeling. However, such work focuses
on attributing visits or functional POI identity rather than representing
atmospheric facets for perceptual place discovery.
VibeMap builds on this line of work but treats atmosphere-aware search
as a joint representation problem involving textual experience, visual
perception, and spatial context.

\subsection{Multimodal Urban Perception and Visual Place Semantics}

Urban atmosphere is not only textual. Many perceptual qualities of place are
visually grounded: dense tree canopies, street-art walls, historic facades,
crowded interiors, playground equipment, or co-working layouts may be more
evident in images than in reviews. Early work used crowdsourced image
comparisons and deep learning to quantify urban perception attributes such as
safety and liveliness~\cite{salesses2013collaborative,dubey2016deepcity}.
More recently, vision-language models have shown potential for extracting
socio-functional and atmospheric attributes from urban imagery and place
photographs~\cite{yan2024urbanclip,urbper2025}.
Closest to our visual motivation, Omni-CityMood~\cite{kubota2025omnicitymood}
studies vision-based urban atmosphere perception from omnidirectional imagery.
VibeMap differs by using visual atmosphere signals as retrieval evidence for
POI-level place discovery, and by combining them with review-derived facets and
spatial context.

The remaining gap is retrieval integration. Most VLM-based urban perception work treats images as objects of classification or geolocalization, rather than as evidence for matching user intent to POIs. It remains unclear how visually inferred attributes should be combined with review-derived semantics, and when visual signals provide complementary evidence rather than label noise. VibeMap therefore uses visual information selectively: a Qwen3-VL-Embedding-based module assigns vibe labels from place photographs and stores them in a parallel retrieval index, allowing us to isolate the contribution of visual vibe assignment beyond review-derived semantics.

\subsection{Spatial Context and Positioning of VibeMap}

Spatial context is central to geographic information retrieval. A place is not
experienced only as an isolated point; its meaning is shaped by its surrounding
neighbourhood, nearby venues, urban morphology, and local social
context~\cite{lynch1960image,tuan1977space,ye2011exploiting}. Traditional spatial analysis
methods such as kernel density estimation, Voronoi-based representations, and
category-vector aggregation capture aspects of urban structure, but are limited
in representing semantic and perceptual qualities of place~\cite{ideofurb2023}.
Recent embedding-based approaches improve the representation of geographic
metadata and POI functions~\cite{enrbuifun2024,ding2023mgeo}, but spatial context is often
treated as auxiliary metadata, a distance feature, or a re-ranking signal.

This treatment is limited for sparse or neutral POIs. A bench, small square, or
fountain may contain little textual evidence, yet its perceived atmosphere may
depend strongly on the surrounding neighbourhood. VibeMap addresses this issue
through contrastive spatial learning: nearby same-vibe POIs are pulled closer in
embedding space, while nearby but atmospherically different POIs are separated.
Thus, neighbourhood context becomes part of the learned atmosphere-aware
representation rather than only a query-time distance adjustment.

Recent work on unsupervised urban land-use mapping with street-view contrastive
clustering and a geographical prior~\cite{che2025contrastive} further shows
that contrastive objectives can exploit spatial coherence in urban
representation learning. VibeMap adapts this principle from region-level land-use
mapping to POI-level atmosphere representation, using same-vibe nearby POIs as
positives and nearby different-vibe POIs as hard negatives.

In summary, prior work has addressed important parts of this problem. To our
knowledge, however, prior work has not jointly addressed three requirements
central to atmosphere-aware POI discovery: preserving thematic multiplicity
within individual venues, grounding atmosphere labels in visual place evidence,
and improving sparse POI representations through neighbourhood-level spatial
coherence. VibeMap is positioned at this intersection.

\section{Methodology}
\label{sec:methodology}

\begin{figure*}[t]
\centering
\includegraphics[width=\textwidth,height=0.5\textheight,keepaspectratio]{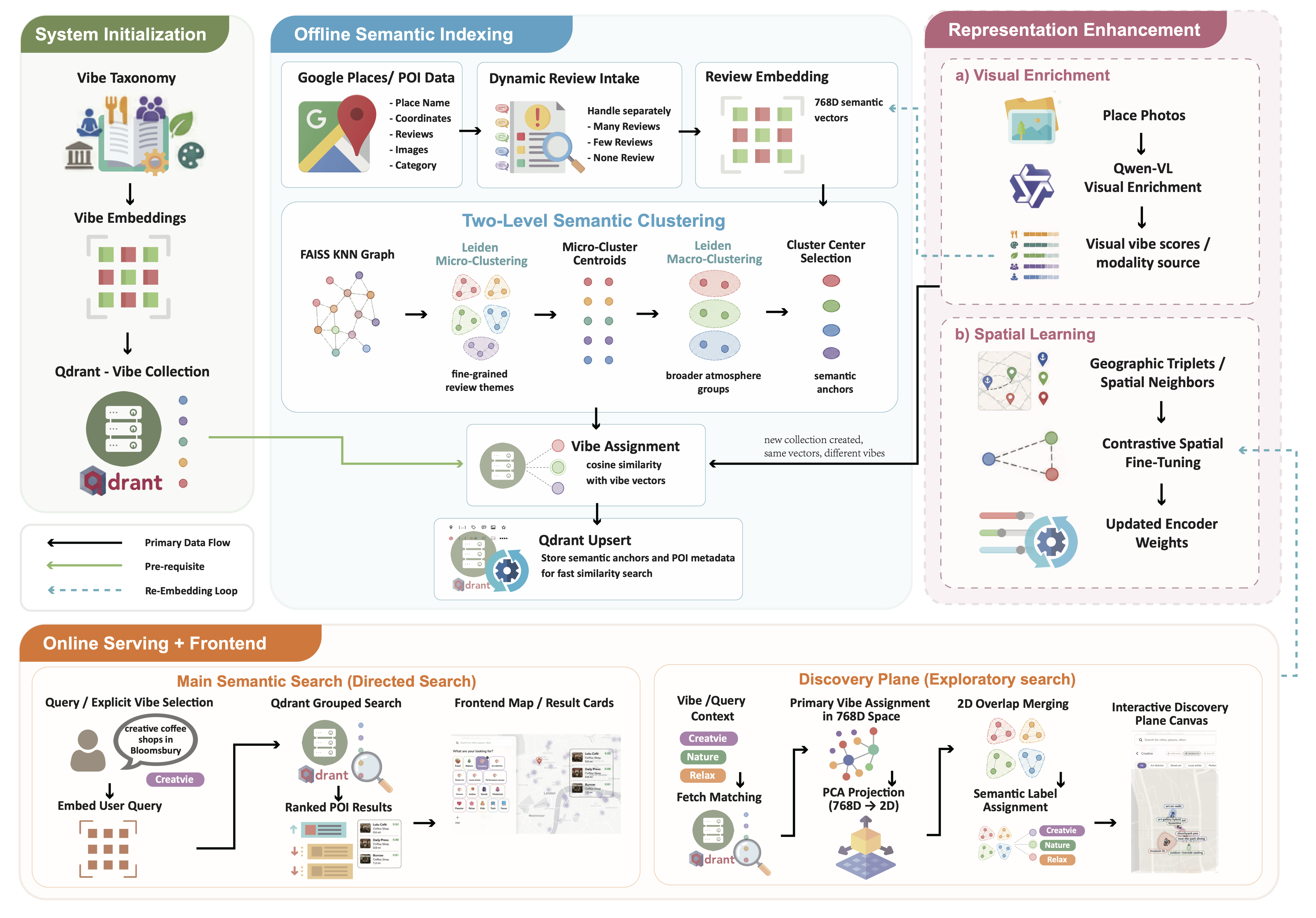}
\caption{VibeMap system overview. The system builds a vibe taxonomy, embeds POI
reviews, extracts semantic anchors through two-level Leiden clustering, assigns
vibe labels, and stores vectors with POI metadata in Qdrant. Optional visual
enrichment and spatial fine-tuning update the representations. Online serving
supports directed semantic search and exploratory browsing through the Discovery
Plane.}
\Description{VibeMap architecture diagram showing vibe initialization, offline
semantic indexing, optional representation enrichment, and online serving with
directed semantic search and exploratory browsing.}
\label{fig:pipeline}
\end{figure*}

VibeMap is a multi-stage \emph{offline--online} framework for
atmosphere-aware point-of-interest (POI) discovery. Given POIs with geographic
coordinates, category metadata, user-generated reviews, and optional place
photographs, VibeMap constructs multi-facet atmosphere-aware representations
for ranked retrieval and exploratory browsing. As shown in
Figure~\ref{fig:pipeline}, the system consists of four stages: system
initialization, offline semantic indexing, multimodal vibe enrichment, and
online serving.

\subsection{System Initialization}
\label{sec:system_initialization}

VibeMap starts from a predefined vibe taxonomy that represents the atmosphere
dimensions exposed to users and used internally for retrieval. The text-derived
taxonomy contains 59 vibe descriptions, including main vibes such as Nature,
Creative, Food, Social, Historical, Active, Relax, Kids, and Focus, together
with their subvibes. Main vibe entries are embedded using their full
natural-language descriptions, which capture the experiential character of each
atmosphere category; subvibe entries are embedded using the phrase itself,
enabling fine-grained subvibe matching at query time. All entries are encoded
using the \nolinkurl{paraphrase-multilingual-mpnet-base-v2}
encoder~\cite{reimers2019sentencebert} and stored in a dedicated Qdrant
collection, referred to as the \emph{vibe collection}. This initialization step
provides the semantic reference space used later to assign interpretable vibe
labels to POI facets.

\subsection{Offline Semantic Indexing}
\label{sec:offline_semantic_indexing}

The offline indexing stage converts raw POI data and reviews into retrievable
atmosphere-oriented facet centers. For each POI, VibeMap takes as input its
name, geographic coordinates, category metadata, user reviews, ratings, and
optional photographs. Because review availability varies across venues, VibeMap
uses a tiered intake strategy. POIs with at least five reviews are processed by
the full two-level clustering pipeline; POIs with one to four reviews store
each review as an individual facet; POIs without reviews use the concatenated
name and available description as a single anchor.

\subsubsection{Review embedding}
Each review is encoded using
\nolinkurl{paraphrase-multilingual-mpnet-base-v2}, producing a
768-dimensional vector~\cite{reimers2019sentencebert}. Where available, the machine-translated text field is preferred over the original review, ensuring consistent embedding quality across languages. All embeddings are
L2-normalised, so dot-product similarity is equivalent to cosine similarity:
\[
\mathbf{e}_i = \mathbf{v}_i / \|\mathbf{v}_i\|,\quad
\mathbf{e}_i \cdot \mathbf{e}_j = \cos(\mathbf{v}_i,\mathbf{v}_j).
\]
This multilingual encoder allows translated and non-English reviews to
contribute to a shared semantic space.

\subsubsection{Two-level semantic clustering}
A single centroid over all reviews collapses distinct experiential signals.
Unlike topic modeling~\cite{blei2003lda} or aspect-based sentiment
methods~\cite{pontiki2014semeval}, VibeMap clusters review embeddings within
each POI to preserve venue-level thematic multiplicity. First, a mutual $k$NN
graph is constructed using FAISS HNSW~\cite{johnson2019faiss} with $k=30$.
An edge $(i,j)$ is retained if
\[
j \in \mathrm{kNN}(i), \quad
i \in \mathrm{kNN}(j), \quad
\cos(\mathbf{e}_i,\mathbf{e}_j) \geq \theta_{\min},
\]
where $\theta_{\min}=0.15$. The mutual constraint suppresses asymmetric noise
edges.

Leiden micro-clustering then partitions the graph into fine-grained review
themes~\cite{traag2019leiden,blondel2008fast}. VibeMap searches over
$\gamma \in \{0.6,0.8,1.0,1.3,1.6,\\2.0,2.6\}$ and selects the partition
maximising the separation between within-cluster and across-cluster edge
weights:
\[
  \gamma^{*} = \operatorname*{arg\,max}_{\gamma}
  \Bigl[\bar{w}_{\mathrm{in}}(\mathcal{P}_\gamma)
  - \bar{w}_{\mathrm{out}}(\mathcal{P}_\gamma)\Bigr].
\]
Micro-cluster centroids are then re-clustered in a second Leiden pass with
$\gamma \in \{0.05,\ldots,1.0\}$ to form broader atmosphere groups. Each micro-cluster centroid is computed as the mean of its member review
embeddings and then L2-normalised to the unit sphere, placing it in the
same cosine similarity space as the original review vectors. Each
micro-cluster centroid inherits its macro-cluster identifier as payload
metadata; no separate macro-centroid vectors are indexed. Macro-cluster identifiers are used for thematic grouping in the discovery plane, where facets from the same macro-cluster are treated as members of a broader atmosphere zone.

\subsubsection{Facet selection and vibe assignment}
For each retained micro-cluster, VibeMap stores the centroid embedding, the
three representative reviews closest to the centroid, and the mean rating. Up
to 30 facet centers are retained per POI, ranked by cluster size. For
review-rich POIs, facets from clusters with fewer than five reviews are
discarded; this filtering is not applied to sparse POIs handled by the fallback
strategy.
Each facet center $\mathbf{c}$ is assigned vibe labels by cosine similarity
against the vibe collection:
\[
  \mathrm{vibes}(\mathbf{c}) =
  \bigl\{v \in \mathcal{V} : \cos(\mathbf{c}, \mathbf{v}) \geq \tau\bigr\},
  \quad \tau = 0.80,
\]
where $\mathcal{V}$ is the set of vibe embedding vectors.
The threshold $\tau = 0.80$ was selected empirically as the point above
which cosine similarity between a facet center and a vibe embedding
reliably reflects thematic correspondence rather than incidental proximity
in the shared representation space.
Labeled facet centers are stored in a Qdrant vector index with payload
fields for vibe labels, location, POI identifier, and POI
name~\cite{qdrant2023}.
A facet with multiple vibe labels is eligible for retrieval under any
query that includes at least one of its assigned vibes, since vibe
filters are evaluated as logical disjunctions over the label set.

\subsection{Multimodal Vibe Enrichment}
\label{sec:multimodal_vibe_enrichment}

The base index is constructed from review-derived text representations. VibeMap
optionally enriches this representation through visual vibe enrichment and
spatial vibe enrichment.

\subsubsection{Visual vibe enrichment}
Text reviews often under-specify visual atmosphere: an ancient woodland and a
manicured urban park may both be described as ``peaceful'' or ``good for
walks,'' while looking substantially different. For POIs with available
photographs, Qwen3-VL-Embedding 8B~\cite{li2026qwen3vl}, a purpose-built multimodal
embedding model, is used to derive visual vibe labels. Each photograph
is encoded via last-token pooling into a 4096-dimensional embedding;
multiple photographs for the same POI are mean-pooled. Vibe descriptions from
an extended visual taxonomy---Active, Creative, Food, Historical, Kids, Nature,
Relax, Social, Tech, and Work---are encoded into the same representation space.
A visual vibe label is assigned when the cosine similarity exceeds
$\tau_{\mathrm{vl}} = 0.45$:
\[
  \mathrm{vibes}_{\mathrm{vl}}(p) =
  \bigl\{v \in \mathcal{V}_{\mathrm{vl}} :
  \cos\!\bigl(\bar{\boldsymbol{\phi}}_p,\, \mathbf{e}_v\bigr)
  \geq \tau_{\mathrm{vl}}\bigr\},
\]
where $\bar{\boldsymbol{\phi}}_p$ is the mean-pooled visual embedding
of all available photographs for POI $p$, and $\mathcal{V}_{\mathrm{vl}}$
is the set of vibe-description embeddings in the visual taxonomy.
Both photographs and vibe descriptions are encoded using the same
instruction prefix, aligning them in a shared representation space. The
visual taxonomy replaces the text label Focus with Work because
productivity-oriented interiors are more directly recognizable from images.

The visual labels are stored in a parallel index,
\texttt{poi\_\allowbreak cluster\_\allowbreak centers\_\allowbreak vl}, using
the same facet embeddings but replacing or augmenting the text-derived vibe
labels. Thus, text-only and VL-enriched conditions share the same retrieval
algorithm and embedding dimensionality; differences in performance can be
attributed to the vibe assignment modality.
Specifically, the VL-enriched index stores the same 768-dimensional
mpnet facet embeddings as the text-only index, with only the vibe label
payload replaced or augmented by visually assigned labels. Encoding the
parallel index with 4096-dimensional VL vectors instead would conflate
two variables---embedding dimensionality and vibe assignment modality---
making it impossible to attribute performance differences to visual vibe
assignment alone. The current design isolates vibe assignment as the
single experimental variable across the two conditions.

\subsubsection{Spatial vibe enrichment}
Sparse or neutral POIs may contain little textual evidence about their
atmosphere, yet their perceived meaning can depend on surrounding
neighbourhoods. VibeMap addresses this through contrastive spatial learning.
Each POI is assigned a primary vibe $v^*(p)$ from the largest review-cluster
facet:
\[
  v^*(p) = \operatorname*{arg\,max}_{v \in \mathcal{V}}
           \cos\!\bigl(\mathbf{c}_{\mathrm{top}}^{(p)},\, \mathbf{e}_v\bigr).
\]
For each anchor POI, a positive example is sampled within 500\,m sharing
at least one vibe label with the anchor, and a hard negative is sampled
within 3{,}000\,m with a different primary vibe, falling back to
corpus-wide negatives when the radius yields no valid candidates:
\begin{align*}
  \mathcal{P}(a) &= \bigl\{p : \mathrm{dist}(a,p) \leq r_+,\;
    \mathrm{vibes}(a) \cap \mathrm{vibes}(p) \neq \emptyset\bigr\}, \\
  \mathcal{N}(a) &= \bigl\{n : \mathrm{dist}(a,n) \leq r_-,\;
    v^*(n) \neq v^*(a)\bigr\},
\end{align*}
where $r_+ = 500$\,m and $r_- = 3{,}000$\,m.
For sparse POIs lacking sufficient review text, atmospheric descriptions
are generated by prompting a language model with the vibe labels and
place categories of nearby venues within 200\,m, providing a textual
anchor for triplet construction without introducing data leakage from
place names.
The encoder is fine-tuned with triplet
loss~\cite{schroff2015facenet,chen2020simclr}:
\[
  \mathcal{L} =
  \max\!\bigl(0,\; d(\mathbf{a},\mathbf{p}) -
  d(\mathbf{a},\mathbf{n}) + m\bigr),
\]
where $d(\cdot,\cdot)=1-\cos(\cdot,\cdot)$ and $m=0.3$. After fine-tuning, the
updated encoder can be used to re-embed POI facets and rebuild the retrieval
index, corresponding to the re-embedding loop in Figure~\ref{fig:pipeline}.

\subsection{Online Serving}
\label{sec:online_serving}

At query time, VibeMap supports two online serving modes: main semantic search and exploratory browsing through the discovery plane.

\subsubsection{Main semantic search}
A user provides a text query, an explicit vibe selection, or a combined
vibe-text input. Text queries are encoded with the same mpnet encoder used for
review embeddings, while explicit vibe selections are applied as Qdrant payload
filters.
When a vibe is selected, the corresponding vibe labels are applied as a
\emph{pre-filter}: Qdrant restricts the candidate set to facet centers whose
payload includes the selected vibe label (logical \textsc{or} across subvibes),
and the text query embedding then ranks within this filtered pool.
This two-stage design preserves semantic specificity: vibe selection constrains
the atmosphere category, while the text component refines the match within it.
When no text query is provided, retrieval proceeds by filter alone, returning
the facet centers with the highest cosine similarity to the vibe embedding.
Given query embedding $\mathbf{q}$, the score of POI $p$ is
\[
  s(p \mid \mathbf{q}) =
  \max_{c \,\in\, \mathcal{C}_p} \cos(\mathbf{q},\, \mathbf{c}),
\]

where $\mathcal{C}_p$ is the set of facet centers indexed for POI $p$. The
highest-scoring facet is returned as the venue's retrieval evidence and shown
in the frontend map and result-card interface.

\subsubsection{Discovery plane}
The discovery plane supports exploratory
browsing~\cite{marchionini2006exploratory} for users who do not have a precise
query. Given a vibe or query context, VibeMap fetches matching facet centers
from Qdrant and clusters them in the original 768-dimensional embedding space
using agglomerative clustering with average linkage and cosine
distance~\cite{ward1963hierarchical}.
The clusters are projected to two dimensions using
PCA~\cite{pearson1901pca} for visualization only; retrieval quality is
unaffected by the projection. Coordinates are scaled to $[-1,1]$, convex hulls
are computed for cluster boundaries, and heavily overlapping hulls are merged
when one hull contains more than 85\% of another cluster's members. Cluster labels are assigned by a contrastive nearest-neighbour lookup:
for each cluster, a contrastive centroid $\tilde{\mathbf{c}} =
\mathrm{L2}(\bar{\mathbf{c}} - \boldsymbol{\mu})$ is computed as the
normalised difference between the cluster centroid $\bar{\mathbf{c}}$
and the global mean $\boldsymbol{\mu}$ across all clusters, then
queried against a dedicated offline phrase index---a Qdrant collection of
short atmospheric descriptors embedded with the same mpnet encoder---to
retrieve the label that best distinguishes the cluster from its neighbours in the current
query context; greedy uniqueness selection ensures each cluster
receives a distinct label.
 The interactive canvas links semantic clusters to their spatial
distribution on the map, supporting atmosphere-based city exploration.
\section{Experiments}
\label{sec:eval}

We evaluate VibeMap on atmosphere-aware POI retrieval in London. The experiments are designed to answer three questions: (Q1) whether multi-facet vibe-based retrieval improves over keyword and single-centroid dense retrieval.
(Q2) when visual vibe enrichment helps or hurts retrieval, and (Q3) whether contrastive spatial learning improves neighbourhood-level semantic coherence.

\subsection{Data Resources}
\label{sec:data_resources}

\paragraph{London POI corpus.}
We construct a London POI corpus to instantiate VibeMap and build its
atmosphere-aware retrieval index. The corpus contains 1{,}333 POIs collected
from Google Places via Apify. For each POI, we collect the name, geographic
coordinates, Google place categories, aggregate rating, user reviews,
per-review ratings, and available place photographs.

The corpus is used for system construction and optional representation
learning. Reviews are used to construct multi-facet POI representations through
multilingual sentence embedding and two-level Leiden clustering. Available
photographs are used for optional Qwen3-VL visual vibe enrichment. POI locations
and assigned primary vibes are used to construct geographic triplets for
contrastive spatial fine-tuning. The corpus is therefore used for indexing and
representation learning, not as a supervised relevance-labeled training set.
Place data was collected via the Google Places API or associated collection
pipeline under applicable terms of service. Place photographs are used solely
for offline vibe inference and are not redistributed. Reviewer identifiers are
not stored or released.

\paragraph{Adversarial evaluation dataset.}
\label{sec:eval_benchmark}
We construct a manually curated adversarial evaluation dataset of 320 test
cases drawn from twelve London POI categories. Each test case was constructed in three steps.
First, a target POI was selected from a London category and assigned
a primary vibe query drawn from the VibeMap taxonomy.
Second, an \texttt{expected\_any\_of} set was compiled by identifying
all corpus POIs with matching vibe assignments and manually verified
atmosphere descriptions.
Third, a \texttt{forbidden} set was assembled by selecting POIs from
the same broad category that share surface-level keywords with the
query but carry a different primary vibe---for example, cafés with
outdoor seating selected as distractors for a ``nature and greenery''
query. Vision-dependency scores were assigned per case by a single
annotator on a $[0,1]$ scale, reflecting the degree to which the
relevant POIs are distinguishable from distractors through visual
atmosphere rather than textual description alone.

As summarized in Table~\ref{tab:eval_benchmark}, each case contains a structured vibe query, an \texttt{expected\_any\_of} set of relevant POIs, a \texttt{forbidden} set of semantically plausible but contextually incorrect distractors, and a vision-dependency score in $[0,1]$. All cases have
vision-dependency scores of at least 0.7. The dataset therefore targets
difficult perceptual queries where text-only retrieval is expected to be
insufficient, rather than average-case category search. This dataset is used
only for retrieval evaluation.
To validate label quality, a second annotator independently assigned vibe
labels to a stratified sample of 50 benchmark cases covering all nine vibe
categories; Cohen's $\kappa = 0.632$ indicates substantial inter-annotator
agreement~\cite{landis1977measurement}.
We plan to release the queries, relevance judgements, and vision-dependency
annotations where licensing and venue policies permit. The dataset will be
released upon acceptance.

\begin{table}[h]
\centering
\renewcommand{\arraystretch}{1.0} 
\begin{tabularx}{0.5\textwidth}{X l X r}
\toprule
\textbf{Category} & \textbf{Vibe} & \textbf{Example POI} & \textbf{Count} \\
\midrule
Forest (ancient woodland) & Nature & Oxleas Wood & 19 \\
Observation Decks & Nature & The View from The Shard & 20 \\
Urban Parks & Nature & Roundshaw Park & 20 \\
Street Art & Creative & Leake Street Arches & 27 \\
Cafés & Food & Nagina Restaurant & 27 \\
Libraries & Mixed$^*$ & The British Library & 50 \\
Historical Landmarks & Hist. & Hampton Court Palace & 26 \\
Active / Sports & Active & Paddington Rec. Ground & 40 \\
Social Venues & Social & Broadway Market & 40 \\
Kids \& Play & Kids & Rumble Tumble Softplay & 17 \\
Relax \& Wellness & Relax & Marshall Street Spa & 17 \\
Food Markets \& Bakeries & Food & Wild Goose Bakery & 17 \\
\midrule
\textbf{Total} & & & \textbf{320} \\
\bottomrule
\end{tabularx}
\vspace{0.3cm}
\caption{Evaluation benchmark composition. $^*$Library tests span five vibes: Focus (18), Social (12), Historical (10), Creative (5), Kids (5).}
\label{tab:eval_benchmark}
\end{table}
\paragraph{Why a custom benchmark is necessary.}
Table~\ref{tab:benchmark_comparison} situates our benchmark against the most
relevant existing resources for evaluating place retrieval.
No public benchmark simultaneously provides (i) a structured atmosphere or
vibe taxonomy as the primary query type, (ii) explicit vision dependency
annotations per query, and (iii) per-query hard negatives (forbidden sets).
GeoGLUE~\cite{li2023geoGLUE} addresses geographic NLP but omits vibe queries
and image data.
Zhang et al.~\cite{zhang2025poi} and UGuideRAG~\cite{tangtourism2025} target
POI retrieval at scale yet rely on keyword or categorical queries without
vision dependency annotation.
MMLANDMARKS~\cite{kristoffersen2025mmlandmarks} provides geo-specific
multi-modal data but targets geolocalization, not experiential retrieval.
The Yelp Open Dataset~\cite{yelp2024dataset} contains POI-linked images and
rich review text, but lacks structured vibe queries, vision dependency
scores, and explicit hard negatives.
Our benchmark fills this gap, enabling rigorous adversarial evaluation of
atmosphere-aware systems.

\begin{table}[h]
\centering\small
\caption{Comparison with related evaluation benchmarks.
\checkmark\,=\,present; $\times$\,=\,absent; (\checkmark)\,=\,implicit only.
Columns: Geo-specific, Vibe/Atmosphere query type, Vision Dependency
annotation, Hard Negatives per query, Multimodal (images), POI-level targets.}
\label{tab:benchmark_comparison}
\begin{tabular}{lcccccc}
\toprule
\textbf{Benchmark} & \textbf{Geo} & \textbf{Vibe} & \textbf{VD} & \textbf{Hard} & \textbf{MM} & \textbf{POI} \\
                   &              &               & \textbf{annot.} & \textbf{neg.} & & \\
\midrule
GeoGLUE~\cite{li2023geoGLUE}                    & \checkmark & $\times$     & $\times$   & $\times$   & $\times$   & $\times$   \\
Zhang et al.~\cite{zhang2025poi}                & \checkmark & $\times$     & $\times$   & $\times$   & $\times$   & \checkmark \\
UGuideRAG~\cite{tangtourism2025}                & \checkmark & (\checkmark) & $\times$   & $\times$   & $\times$   & \checkmark \\
MMLANDMARKS~\cite{kristoffersen2025mmlandmarks} & \checkmark & $\times$     & $\times$   & $\times$   & \checkmark & \checkmark \\
Yelp Open Dataset~\cite{yelp2024dataset}        & \checkmark & (\checkmark) & $\times$   & $\times$   & \checkmark & \checkmark \\
\midrule
\textbf{Ours (320 cases)}                       & \checkmark & \checkmark   & \checkmark & \checkmark & \checkmark & \checkmark \\
\bottomrule
\end{tabular}
\end{table}

\subsection{Implementation Setup}
\label{sec:implementation}

Reviews are processed in multilingual form: when available, the
\texttt{textTranslated} field is preferred over raw text. The resulting text
index contains 1{,}605 facet centers from 1{,}333 unique POIs. Visual
enrichment is available for 336 POIs, corresponding to 25\% of the corpus.
Review embeddings are generated using
\nolinkurl{paraphrase-multilingual-mpnet-base-v2}; vector search and grouped
retrieval are implemented with Qdrant; and Qwen3-VL-Embedding 8B~\cite{li2026qwen3vl} is used for vibe
assignment from place photographs.

For spatial context learning, we construct 2{,}000 triplets from the London
POI corpus. Each triplet consists of an anchor POI, a same-vibe positive
within 500\,m, and a different-vibe hard negative within 3{,}000\,m. The
encoder is fine-tuned for three epochs with learning rate $10^{-5}$ and triplet
margin $m=0.3$.

Key hyperparameters were set as follows. The micro-clustering grid
$\gamma \in \{0.6, 0.8, 1.0, 1.3, 1.6, 2.0, 2.6\}$ was chosen to span
fine-to-coarse resolutions in the Leiden parameter space; the 30-facet cap
balances semantic coverage against retrieval index density. The vibe similarity
threshold $\tau=0.80$ was set empirically for the 768-dim mpnet space to avoid
spurious low-confidence assignments; a lower threshold $\tau=0.45$ is used for
the 4096-dim Qwen3-VL space, where magnitude distributions differ. The 500\,m positive radius approximates a local walking-scale neighbourhood,
while the 3{,}000\,m negative radius samples geographically nearby but
cross-neighbourhood contrasts. The margin $m=0.3$ follows common practice in
triplet-loss settings and was selected to provide a moderate separation
constraint under cosine distance.

\subsection{Baselines and Metrics}
\label{sec:baselines_metrics}

We compare VibeMap against keyword baselines, single-centroid dense retrieval
models, and an internal ablation.

\begin{itemize}
\item \textbf{BM25 (name\,+\,cats):} BM25 over POI names and category
tags, without review text.

\item \textbf{BM25 (full text):} BM25 index over POI names, categories, and up
to three representative review snippets per cluster
center~\cite{robertson2009probabilistic}.

\item \textbf{multilingual-e5-large (SC):} A single-centroid dense retrieval
baseline using mean-pooled review embeddings, one vector per
POI~\cite{wang2024multilingual}.

\item \textbf{BGE-M3 (SC):} A single-centroid dense retrieval baseline using
mean-pooled review embeddings~\cite{chen2024bge}.

\item \textbf{mpnet SC (no Leiden):} A single-centroid ablation using the same
mpnet encoder as VibeMap but without Leiden clustering or vibe gating. This
isolates the combined contribution of multi-facet representation and
vibe-aware filtering.

\item \textbf{VibeMap (text-only):} The full system using text-derived facet
embeddings and text-assigned vibe labels.

\item \textbf{VibeMap (VL-enriched):} The full system using the same facet
embeddings but Qwen3-VL-assigned visual vibe labels where available.
\end{itemize}

\paragraph{Metrics.}
We report Hit Rate at $k$ (HR@$k$), the fraction of test cases for which at
least one expected POI appears in the top-$k$ results, and Mean Reciprocal Rank
at $k$ (MRR@$k$), which rewards methods that rank the first relevant result
higher:
\[
\text{MRR@}k =
\frac{1}{N}
\sum_{i=1}^{N}
\begin{cases}
\frac{1}{\mathrm{rank}(r_1^{(i)})}, & \mathrm{rank}(r_1^{(i)}) \leq k, \\
0, & \text{otherwise}.
\end{cases}
\]

\subsection{Main Retrieval Results}
\label{sec:main_results}

\begin{table}[h]
\centering\small
\caption{Retrieval performance on the 320-case adversarial evaluation dataset.
SC\,=\,single-centroid. Bold indicates best per column.}
\label{tab:main_results}
\begin{tabular}{lcccc}
\toprule
\textbf{Condition} & \textbf{HR@3} & \textbf{HR@5} & \textbf{HR@10} &
\textbf{MRR@10} \\
\midrule
BM25 (name\,+\,cats)          & 1.6\% & 3.1\% & 5.9\% & 0.016 \\
BM25 (full text)              & 2.5\% & 5.6\% & 8.8\% & 0.023 \\
\midrule
e5-large (SC)                 & 1.2\% & 1.9\% & 3.1\% & 0.011 \\
BGE-M3 (SC)                   & 1.2\% & 1.6\% & 3.1\% & 0.010 \\
mpnet (SC, no Leiden)         & 2.2\% & 3.8\% & 6.6\% & 0.021 \\
\midrule
\textbf{VibeMap (text-only)}  & \textbf{4.1\%} & \textbf{6.2\%} &
\textbf{10.6\%} & \textbf{0.033} \\
VibeMap (VL-enriched)         & 2.8\% & 4.7\% & 8.1\% & 0.026 \\
\bottomrule
\end{tabular}
\end{table}

The absolute HR@10 values should be interpreted in the context of the benchmark design. The task is not broad category retrieval: each query is an adversarial perceptual case evaluated over a 1{,}333-POI London corpus, with relevant sets restricted to manually specified \texttt{expected\_any\_of} POIs and distractors chosen to be semantically plausible. Under this setting, even BM25 over full text reaches only 8.8\% HR@10, and general-purpose single-centroid dense retrievers reach 3.1\%. Random retrieval yields HR@10 $\approx 0.75\%$; VibeMap's 10.6\% is 14$\times$ above chance. The relevant comparison is therefore relative system improvement under adversarial perceptual intent, where VibeMap
improves over the strongest BM25 baseline and the mpnet single-centroid ablation.
A targeted sub-vibe experiment on the Bar category (43 POIs) yields HR@10 of
25\%, showing that finer-grained vibe specificity substantially narrows the
retrieval challenge and confirming that Food/Caf\'e zero-recall reflects a
taxonomy granularity issue rather than an architectural failure.

Table~\ref{tab:main_results} shows that VibeMap (text-only) achieves the best
overall performance, with HR@10 of 10.6\% and MRR@10 of 0.033. Compared with
BM25 over full text, it improves HR@10 by 20\% relative and MRR@10 by 43\%
relative. Compared with the mpnet single-centroid ablation, VibeMap improves
HR@10 from 6.6\% to 10.6\%, a 4.0 percentage-point gain using the same base
encoder. This indicates that the improvement is not due only to the embedding
model, but to the combined effect of multi-facet representation and vibe-aware
retrieval.

\begin{figure}[t]
\centering
\begin{tikzpicture}
\begin{axis}[
  xbar, bar width=7pt,
  width=0.9\columnwidth, height=5.5cm,
  symbolic y coords={
    {e5-large (SC)},{BGE-M3 (SC)},{BM25 name+cats},
    {mpnet (SC)},{BM25 full text},{VibeMap VL},{VibeMap Text}
  },
  ytick={{e5-large (SC)},{BGE-M3 (SC)},{BM25 name+cats},
         {mpnet (SC)},{BM25 full text},{VibeMap VL},{VibeMap Text}},
  y tick label style={font=\footnotesize},
  xlabel={HR@10 (\%)},
  xmin=0, xmax=14,
  enlarge y limits=0.1,
  tick align=outside,
  xmajorgrids=true,
  grid style={dotted,gray!50},
  nodes near coords,
  nodes near coords align={horizontal},
  every node near coord/.style={font=\tiny},
]
\addplot[fill=gray!45, draw=gray!65, bar shift=0pt] coordinates {
  (3.1,{e5-large (SC)})(3.1,{BGE-M3 (SC)})
  (5.9,{BM25 name+cats})(6.6,{mpnet (SC)})(8.8,{BM25 full text})
};
\addplot[fill=violet!45, draw=violet!70, bar shift=0pt] coordinates {
  (3.1,{e5-large (SC)})(3.1,{BGE-M3 (SC)})
  (5.9,{BM25 name+cats})(6.6,{mpnet (SC)})(8.8,{BM25 full text})
  (8.1,{VibeMap VL})(10.6,{VibeMap Text})
};
\end{axis}
\end{tikzpicture}
\caption{HR@10 across all conditions (Table~\ref{tab:main_results}), sorted by
performance. VibeMap (text-only) outperforms all baselines; VL-enriched
VibeMap exceeds all single-centroid dense retrievers but falls below
text-only on this adversarial benchmark.}
\label{fig:hr10_comparison}
\end{figure}
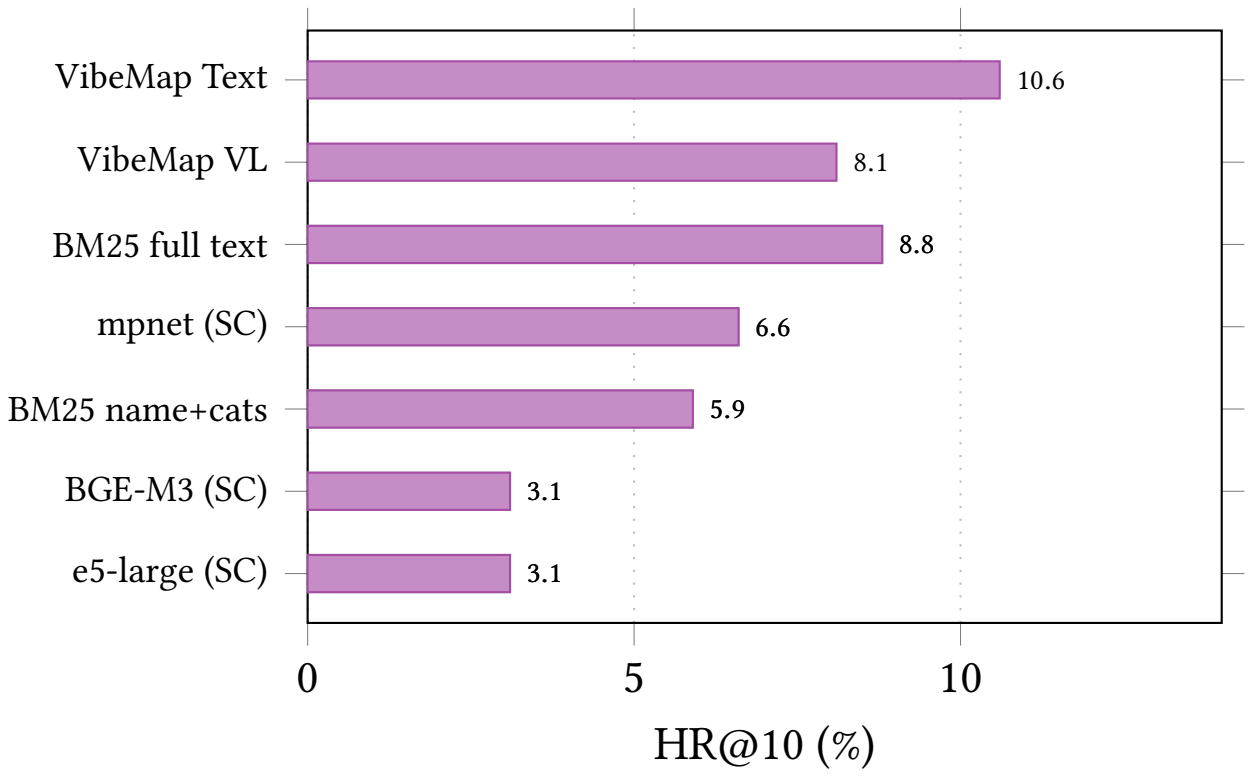

The single-centroid dense retrievers perform poorly on this adversarial
evaluation dataset. Both multilingual-e5-large and BGE-M3 achieve 3.1\% HR@10,
below BM25 over names and categories. This suggests that general-purpose dense
retrieval does not automatically solve atmosphere-aware POI retrieval when each
venue is compressed into one vector.

The VL-enriched condition reaches HR@10 of 8.1\%, outperforming all
single-centroid dense baselines but underperforming text-only VibeMap. This
motivates a more detailed category-level analysis of when visual labels provide
useful complementary evidence.

\subsection{Visual Enrichment Analysis}
\label{sec:visual_analysis}

To examine how Qwen3-VL changes atmosphere labeling, we compare text-assigned
and VL-assigned vibe distributions over the 1{,}605 facet centers
(Table~\ref{tab:vibe_dist}).

\begin{table}[h]
\centering
\caption{Cluster center vibe distribution: text-assigned vs.\ Qwen3-VL-assigned
labels, for vibes present in both taxonomies.}

\label{tab:vibe_dist}
\begin{tabular}{lrr}
\toprule
\textbf{Vibe} & \textbf{Text} & \textbf{VL} \\
\midrule
Active     & 133 & 244 \\
Creative   & 147 &  88 \\
Food       & 779 & 394 \\
Historical &  66 &   4 \\
Kids       & 325 & 241 \\
Nature     & 370 & 215 \\
Relax      &  30 &   1 \\
Social     & 144 & 128 \\
\bottomrule
\end{tabular}
\end{table}

The two label sources produce substantially different distributions. Qwen3-VL
assigns more Active labels, reflecting its ability to recognize sports
facilities, gyms, and activity-oriented visual scenes. By contrast, Historical and Relax are much less frequent in the visual
condition, suggesting that these categories are more reliably captured by review
language than by heterogeneous place photographs.
The near-absence of VL-assigned Historical labels (4 of 1,605 facet centres)
likely reflects a description calibration issue rather than a genuine visual
finding: the vibe description used for Historical in the visual taxonomy
emphasises abstract heritage concepts rather than concrete visual markers such
as period artefacts, ornate fa\c{c}ades, or museum display cases.
We treat this as a known limitation of the current visual taxonomy and note it
as a direction for future refinement.

This distributional shift helps explain the aggregate results. Visual labels
provide complementary evidence when the target atmosphere has visible scene
cues, but they can introduce noise when the relevant cues are cultural,
historical, subjective, or primarily expressed in text.

\subsection{Per-Category Retrieval Results}
\label{sec:per_category}

\begin{table}[h]
\centering\small
\caption{Per-category HR@10 and MRR@10 on the 320-case evaluation dataset.
Bold indicates the better condition between text-only and VL-enriched VibeMap.}
\label{tab:per_category}
\begin{tabular}{llccccc}
\toprule
\textbf{Category} & \textbf{Vibe} & $n$ &
\multicolumn{2}{c}{\textbf{HR@10}} &
\multicolumn{2}{c}{\textbf{MRR@10}} \\
\cmidrule(lr){4-5}\cmidrule(lr){6-7}
& & & Text & VL & Text & VL \\
\midrule
Forest      & Nature     & 19 & 5.3\%  & \textbf{26.3\%} & 0.008 & \textbf{0.073} \\
Obs.\ Decks & Nature     & 20 & 0.0\%  & 0.0\%           & 0.000 & 0.000 \\
Parks       & Nature     & 20 & \textbf{20.0\%} & 10.0\% & \textbf{0.060} & 0.016 \\
Street Art  & Creative   & 27 & 14.8\% & 14.8\%          & 0.066 & 0.066 \\
Caf\'es  & Food       & 27 & 0.0\%  & 0.0\%           & 0.000 & 0.000 \\
Library     & Mixed      & 50 & 0.0\%  & 0.0\%           & 0.000 & 0.000 \\
Historical  & Historical & 26 & \textbf{19.2\%} & 3.8\%  & \textbf{0.051} & 0.039 \\
Active      & Active     & 40 & \textbf{15.0\%} & 5.0\%  & \textbf{0.056} & 0.007 \\
Social      & Social     & 40 & 15.0\% & \textbf{20.0\%} & 0.037 & \textbf{0.063} \\
Kids        & Kids       & 17 & 17.6\% & \textbf{23.5\%} & \textbf{0.083} & 0.057 \\
Relax       & Relax      & 17 & \textbf{29.4\%} & 0.0\%  & \textbf{0.058} & 0.000 \\
Food        & Food       & 17 & 0.0\%  & 0.0\%           & 0.000 & 0.000 \\
\midrule
\textbf{Overall} & & \textbf{320} & \textbf{10.6\%} & 8.1\% &
\textbf{0.033} & 0.026 \\
\bottomrule
\end{tabular}
\end{table}

Table~\ref{tab:per_category} shows that visual enrichment is selective rather
than uniformly beneficial. It improves Forest from 5.3\% to 26.3\% HR@10,
Social from 15.0\% to 20.0\%, and Kids from 17.6\% to 23.5\%. These categories
contain visually distinctive cues such as woodland texture, dense canopy,
interior crowding, lighting, or play equipment. In these cases, place
photographs provide information that may be under-specified in reviews.

Text-derived labels remain stronger for Historical, Active, and Relax
categories. These categories are often expressed through review vocabulary,
for example through references to heritage, activity type, calmness, or
ambience, while the relevant cues may not be consistently visible in
low-resolution or heterogeneous Google Places photographs. This supports a
selective deployment strategy: visual enrichment should be used when the target
atmosphere is visually grounded, rather than applied uniformly to all queries.

Several zero-recall categories expose practical limitations of the current
prototype. Observation Decks involve a taxonomy mismatch: scenic-view intent is
queried as Nature, while venues such as The Shard and Sky Garden are labeled as
Social or built-environment places. Library results are affected by data
coverage because some expected branch libraries are absent from the
1{,}333-POI crawl. Food and Caf\'e expose a dense-cluster problem: the Food
vibe contains 779 facet centers, and the current two-level clustering does not
sufficiently split this crowded semantic subspace. In a targeted bar sub-vibe
setting with 43 POIs, HR@10 reaches 25\%, suggesting that finer-grained
sub-vibe modeling may improve dense categories.
\begin{figure}[h]
\centering
\begin{tikzpicture}
\begin{axis}[
  xbar, bar width=5pt,
  width=\columnwidth, height=6.5cm,
  symbolic y coords={Food*,Relax,Kids,Social,Active,Hist,StrArt,Parks,Forest},
  ytick=data,
  y tick label style={font=\footnotesize},
  xlabel={HR@10 (\%)},
  xmin=0, xmax=35,
  legend style={at={(0.70,0.85)},anchor=north west,font=\footnotesize},
  enlarge y limits=0.08,
  tick align=outside,
  xmajorgrids=true,
  grid style={dotted,gray!50},
]
\addplot[fill=blue!60!white, draw=blue!80!black] coordinates {
  (0,Food*)(29.4,Relax)(17.6,Kids)(15.0,Social)(15.0,Active)
  (19.2,Hist)(14.8,StrArt)(20.0,Parks)(5.3,Forest)
};
\addplot[fill=orange!70!white, draw=orange!90!black] coordinates {
  (0,Food*)(0,Relax)(23.5,Kids)(20.0,Social)(5.0,Active)
  (3.8,Hist)(14.8,StrArt)(10.0,Parks)(26.3,Forest)
};
\legend{Text-only, VL-enriched}
\end{axis}
\end{tikzpicture}
\caption{Per-category HR@10 for the 9 evaluated categories.
VL-enrichment improves visually grounded categories (Forest, Social, Kids);
text-only wins for review-rich atmospheres (Historical, Active, Relax).
Food* and three further categories (Obs.\ Decks, Caf\'e, Library) score zero
across both conditions due to taxonomy mismatch, data-coverage gaps, and
dense-cluster saturation (see Section~\ref{sec:per_category}).}
\label{fig:per_category_bar}
\end{figure}
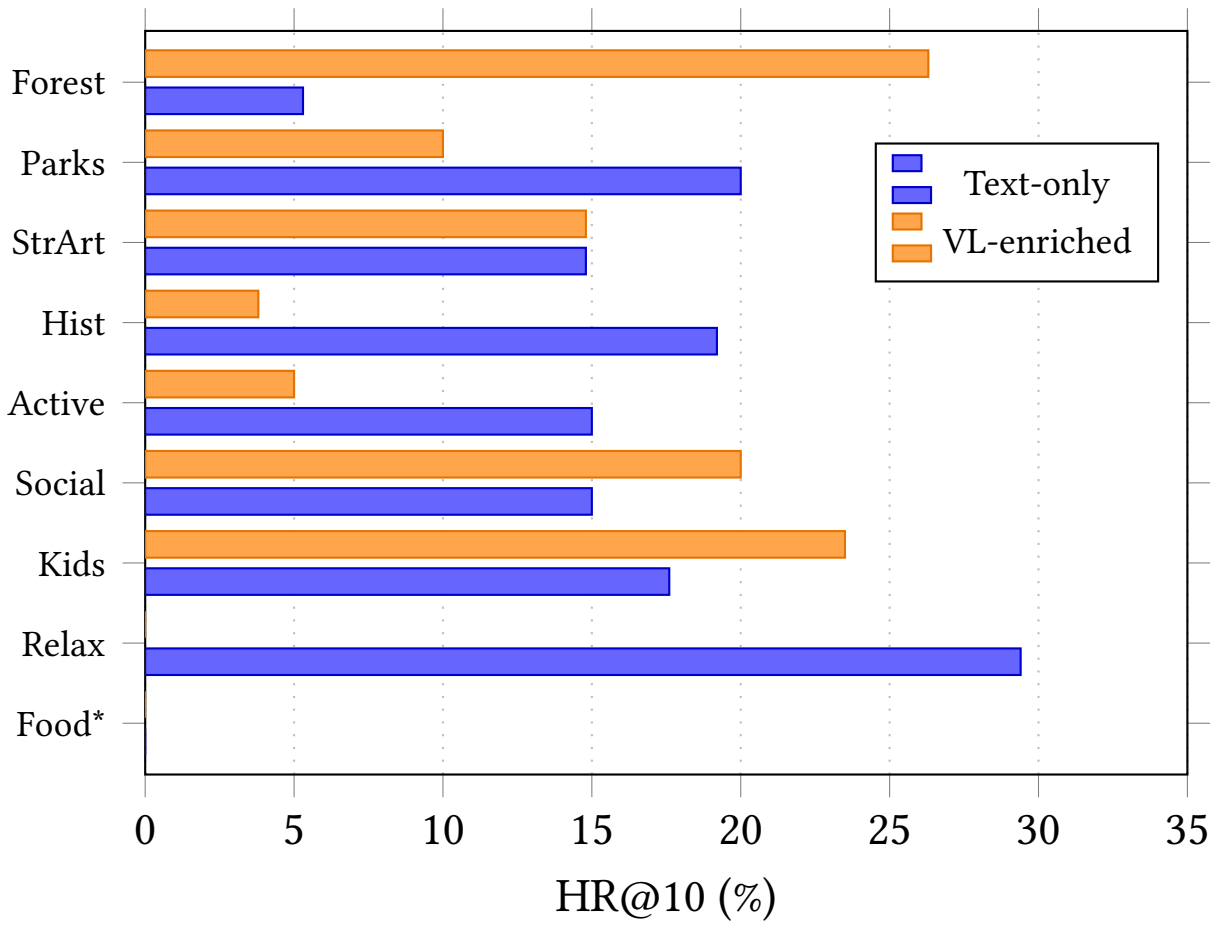

\subsection{Spatial Context Learning Results}
\label{sec:spatial_eval}

We evaluate contrastive spatial learning using a held-out 20\% split of the
geographic triplets. We report two representation-level metrics.
\emph{Triplet accuracy} measures the fraction of triplets where the anchor is
closer to the positive than to the hard negative. \emph{Neighbourhood
coherence} measures mean intra-vibe cosine similarity among POI pairs that
share a primary vibe within 200\,m.

\begin{table}[h]
\centering
\caption{Contrastive fine-tuning results on London POI triplets. For retrieval rows, Spatial FT is standalone re-indexing; Ensemble uses $\alpha{=}0.6$. $\Delta$ is vs.\ Base.}
\label{tab:contrastive}
\resizebox{\columnwidth}{!}{%
\begin{tabular}{lcccc}
\toprule
\textbf{Metric} & \textbf{Base} & \textbf{Spatial FT} & \textbf{Ensemble} & \textbf{$\Delta$} \\
\midrule
Triplet accuracy          & 37.95\% & 84.70\% & ---    & +46.8\,pp \\
Neighbourhood coherence   & 0.621   & 0.758   & ---    & +22.1\%\,rel. \\
STS-B Spearman            & 0.889   & 0.882   & ---    & $-$0.007 \\
\midrule
HR@5                      & 6.9\%   & 5.4\%   & 7.6\%  & +0.7\,pp \\
MRR@10                    & 3.30\%  & 3.04\%  & 3.35\% & +0.05\,pp \\
HR@10                     & 10.8\%  & 9.0\%   & 10.8\% & 0.0\,pp \\
\bottomrule
\end{tabular}%
}
\end{table}

STS-B Spearman (0.889 $\to$ 0.882) indicates that general semantic
similarity is preserved after fine-tuning.

Table~\ref{tab:contrastive} shows that contrastive fine-tuning improves triplet
accuracy from 37.95\% to 84.70\% and neighbourhood coherence from 0.621 to
0.758. These results indicate that the model learns to place geographically
proximate same-vibe POIs closer while separating nearby but atmospherically
different POIs. This supports the use of geographic context for representing
sparse or neutral venues whose own text is limited.

\begin{figure*}[t] \centering \begin{minipage}[t]{0.48\textwidth} \centering \includegraphics[width=\linewidth]{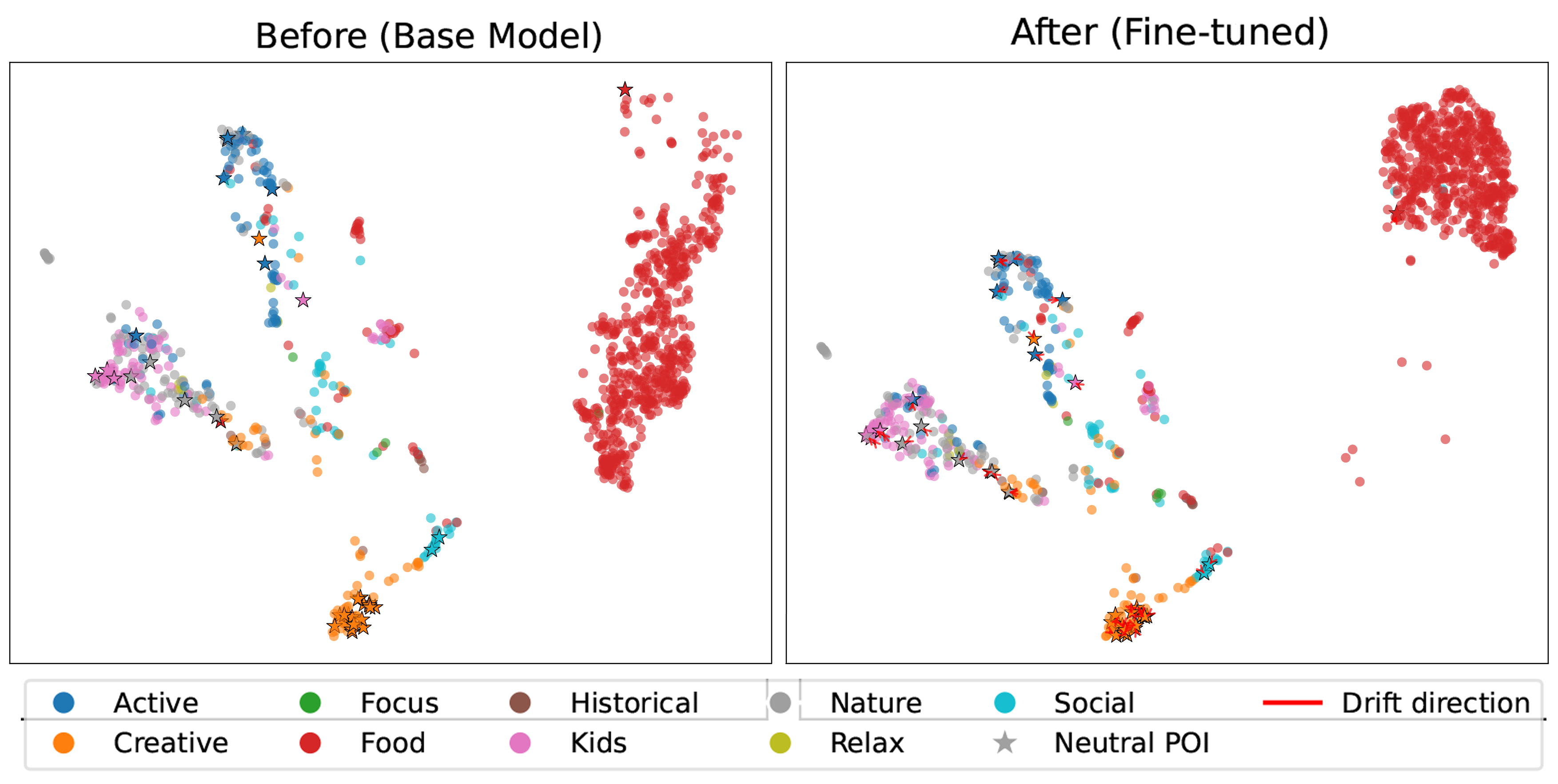} \caption{UMAP~\cite{mcinnes2018umap} projection of POI embeddings before and after contrastive fine-tuning. Colour encodes primary vibe. After training, neutral POIs (diamonds) drift toward the dominant vibe cluster of their geographic neighbourhood.} \label{fig:umap} \end{minipage} \hfill \begin{minipage}[t]{0.48\textwidth} \centering \includegraphics[width=\linewidth]{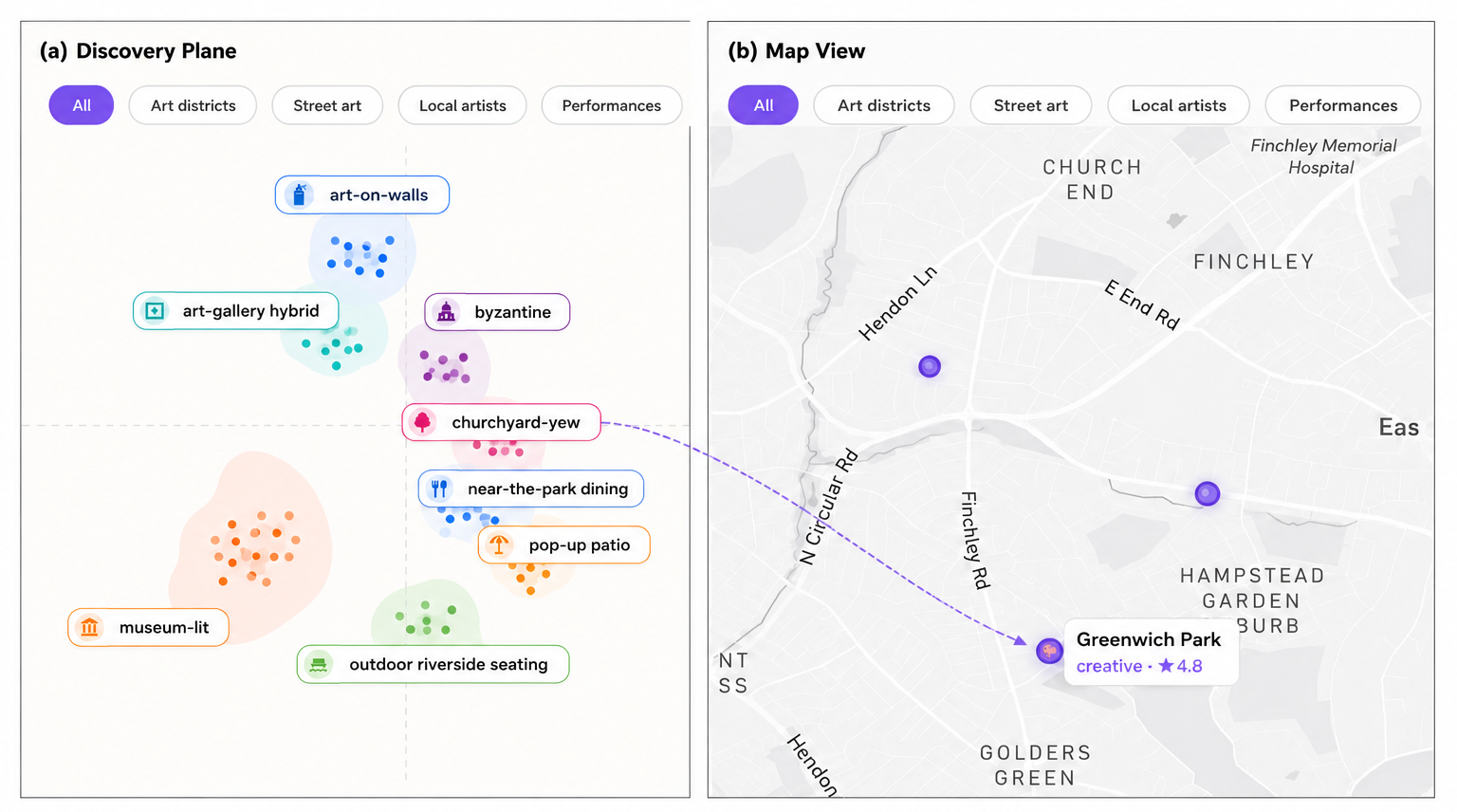} \caption{Exploration of the churchyard-yew cluster across coordinated views.
(a) The Discovery Plane shows the selected cluster for a ``London Creative vibe''
query against related concepts. (b) The Map View shows the corresponding POI
locations.} \label{fig:discovery_plane} \end{minipage} \end{figure*}

Figure~\ref{fig:umap} provides a qualitative view of this effect. After
fine-tuning, neutral POIs move toward the dominant vibe clusters of their
surrounding areas, suggesting that contrastive spatial learning improves local
semantic coherence rather than merely increasing global embedding separation.

Figure~\ref{fig:discovery_plane} illustrates how the discovery plane connects
semantic exploration with geographic inspection. Users can inspect an
atmosphere-oriented cluster in the embedding view and then locate the same POIs
on the map, supporting exploratory browsing beyond ranked retrieval.

The retrieval rows of Table~\ref{tab:contrastive} show that directly rebuilding
the index with the spatial encoder introduces a trade-off: neighbourhood
coherence improves markedly, but standalone HR@10 decreases from 10.8\% to
9.0\%. This suggests that contrastive spatial fine-tuning strengthens local
vibe coherence while partially competing with query--POI semantic matching. We therefore apply hybrid re-ranking,
$s = 0.6\,s_{\mathrm{base}} + 0.4\,s_{\mathrm{spatial}}$. As shown in
Table~\ref{tab:contrastive}, the ensemble recovers the retrieval gap: HR@5
improves to 7.6\% (+0.7\,pp), MRR@10 improves to 3.35\% (+0.05\,pp), and HR@10
is preserved at 10.8\%. This indicates that spatial fine-tuning is more useful
as a complementary re-ranking signal than as a replacement for the base semantic
encoder.

\section{Discussion}
\label{sec:discussion}
VibeMap shows that atmosphere-aware geographic search benefits from intent-sensitive place representations rather than generic semantic matching alone. Using the same MPNet encoder, VibeMap improves HR@10 from 6.6\% in the single-centroid ablation to 10.6\% with text-only, indicating that Leiden-derived vibe facets and vibe-aware matching provide the main retrieval gain. Visual evidence is complementary but selective: vision--language enrichment helps visually distinctive categories such as Forest (+21 percentage points HR@10), while review-derived labels remain stronger for categories such as Historical, Active, and Relax, whose meanings depend more on activities, narratives, and subjective evaluations than on directly observable visual attributes. Spatial context contributes a different signal. Contrastive spatial fine-tuning improves neighbourhood coherence from 0.621 to 0.758, but directly re-indexing places with the spatially fine-tuned encoder reduces retrieval accuracy relative to the original VibeMap representation. This reflects a trade-off rather than a failure of spatial learning: the spatial objective encourages local geographic consistency, whereas open-ended vibe queries may require retrieving atmospherically similar places across different neighbourhoods. The hybrid ensemble addresses this trade-off by retaining the retrieval-aligned VibeMap encoder and using spatial information as an auxiliary ranking signal, preserving HR@10 at 10.8\% while improving neighbourhood coherence. 

Several limitations remain. The evaluation is limited to London, leaving cross-city generalization and taxonomy transferability untested. Image coverage is incomplete, and the text-derived and visual vibe taxonomies are not fully aligned. Dense categories such as Food also require finer sub-vibe modeling. In addition, the contrastive triplet labels are fixed during fine-tuning, and the vibe similarity threshold $\tau$ and spatial radii of 500\,m and 3{,}000\,m were selected empirically rather than through a full hyperparameter ablation. Finally, vibe labels should be interpreted as aggregate perceptual proxies rather than objective descriptions of place. Because they are derived from user-generated reviews, they may reflect demographic, linguistic, or socioeconomic biases in who visits, writes about, and evaluates places. Future work will evaluate multi-city transfer, improve text--vision taxonomy alignment, refine dense sub-vibes, and conduct task-based user studies of the Discovery Plane.
\section{Conclusion}
\label{sec:conclusion}

We presented VibeMap, an atmosphere-aware urban mapping system for perceptual
POI discovery. VibeMap represents venues as multiple review-derived facets,
assigns interpretable vibe labels, enriches them with visual evidence from place
photographs, and incorporates spatial context through contrastive learning. On a
320-case adversarial London benchmark, VibeMap outperforms keyword and
single-centroid dense baselines; visual enrichment helps selectively for
visually distinctive categories, while hybrid spatial re-ranking preserves HR@10
and improves HR@5 by 0.7\,pp. Future work will extend VibeMap to multi-city
settings, align text and visual vibe taxonomies, refine sub-vibes, and evaluate
the discovery plane with users.


\bibliographystyle{ACM-Reference-Format}
\bibliography{references}

\end{document}